\documentclass{article}
\usepackage{spconf,amsmath,amssymb,graphicx}
\usepackage[table]{xcolor}
\usepackage{booktabs}
\usepackage{multirow}
\usepackage{placeins}
\usepackage{float}  % 增加。想让表格尽量固定在当前位置，最直接的是用 float 宏包提供的 [H]
\usepackage{hyperref}

\let\oldthebibliography\thebibliography
\renewcommand{\thebibliography}[1]{%
  \oldthebibliography{#1}%
  \setlength{\itemsep}{1pt}%
}

\newcommand{\venuecite}[2]{~{\small #1~\cite{#2}}}

\newcommand{\improved}[1]{\textbf{#1}}
\newcommand{\bestcell}[1]{\cellcolor{black!15}\textbf{#1}}

\title{Reliability-Guided Large Neighborhood Search for Eroded Jigsaw Puzzle Reassembly}

\name{Changxin Ye, Xinyu Ye, Xinyi Xu$^{\dagger}$, Junbao Zhuo
\thanks{$^{\dagger}$Corresponding author: xyxu.xd@gmail.com.
This work was supported by the Young Scientists Fund of the
National Natural Science Foundation of China (Grant No.~62306030), and the Fundamental Research Funds for the Central Universities (Grant No.~00007895, Grant No.~FRF-TP-25-039).}}
\address{School of Computer and Communication Engineering,\\University of Science and Technology Beijing, Beijing, China}

\begin{document}
\ninept
\maketitle

% 9-9日官方邮件回复，摘要按照系统为准，200个单词以内都可以，关键词最多 5 个。
\begin{abstract}

Jigsaw puzzle solving integrates visual perception and spatial reasoning,
with applications in human cognitive training and cultural heritage
restoration.
End-to-end methods obscure whether errors arise from perception or
reasoning. Prior two-stage methods enable stage-wise analysis but lack reliable compatibility estimates under erosion.
We therefore establish a strong ViT-Tiny perception baseline in a
two-stage framework that separates perception from reasoning.
Our analysis reveals two main failure modes.
% Our analysis reveals two main failure modes, as shown in Fig.~\ref{fig:motivation_examples}.
\textit{(a) Region shift}: a correctly assembled region is displaced
as a whole.
\textit{(b) Local ambiguity}: visually similar neighbors receive
comparable compatibility scores, making their relative positions
ambiguous.
To address these failure modes, we propose Reliability-Guided Large Neighborhood Search (RG-LNS).
To correct region shifts, we design a reliability-guided destroy
operator that preserves a reliable region's internal arrangement and
allows repair to explore all feasible translations.
To resolve local ambiguities, the constrained search space enables beam search to retain multiple hypotheses. These hypotheses are compared using richer evidence from newly formed adjacencies, reducing error propagation.
We achieve state-of-the-art perfect accuracy (PA), outperforming the best competing
methods by $\textbf{33.4\%}$, $\textbf{28.2\%}$, and $\textbf{37.7\%}$ on GAP-5, JPwLEG-5, and ImageNet-LSEJ, respectively.
Code and data are available at
\url{https://github.com/ChangxinYe/RG-LNS}.

\end{abstract}


% \vspace{-1pt}
\section{Introduction}
\label{sec:intro}
% \vspace{-1pt}

Jigsaw puzzle solving integrates visual perception and spatial
reasoning, two abilities central to human cognition and progress
toward artificial general intelligence (AGI)~\cite{lyu2025jigsaw}.
It has applications in document recovery and archaeological
reconstruction~\cite{bridger2020solving,shahar2026missing}, where
erosion weakens boundary cues and complicates reassembly.

Existing methods generally follow end-to-end or two-stage paradigms.
Recent end-to-end methods integrate visual representation learning
with layout prediction and achieve state-of-the-art
performance~\cite{shahar2026missing,liu2024solving,
scarpellini2024diffassemble,kim2025solving,elkin2026puzlm}.
However, their coupled pipelines obscure whether reconstruction
errors originate in visual perception or spatial reasoning.
Even the best previously reported PA on GAP-5 is only
$0.3\%$~\cite{shahar2026missing}.
Two-stage methods instead estimate directional compatibility before
recovering a layout through greedy or combinatorial
optimization~\cite{pomeranz2011fully,gallagher2012jigsaw,
sholomon2013genetic,yu2016solving,adamczewski2015discrete}.
This separation supports stage-wise analysis, but the performance of
prior two-stage methods remains limited by unreliable compatibility
estimation under severe erosion despite advances in boundary
completion and learned embeddings~\cite{bridger2020solving,
rika2022ten,rika2022edge2vec,paumard2020deepzzle,
song2023solving}.

\begin{figure}[t]
\centering
% \vspace{-3pt}
\begin{minipage}[t]{0.49\columnwidth}
    \centering
    \includegraphics[width=\linewidth]{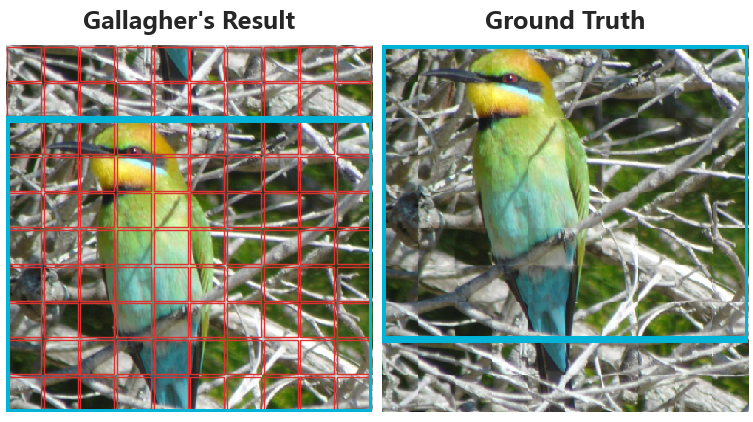}
    \\[-3pt]
    \centerline{(a) Region shift}
\end{minipage}\hfill
\begin{minipage}[t]{0.49\columnwidth}
    \centering
    \includegraphics[width=\linewidth]{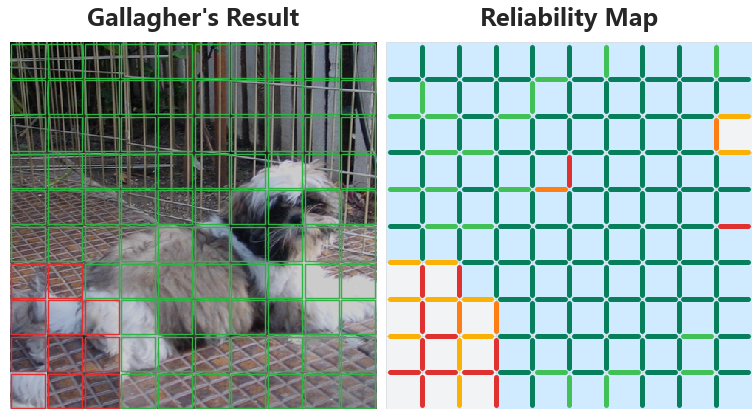}
    \\[-3pt]
    \centerline{(b) Local ambiguity}
\end{minipage}
\vspace{-6pt}
\caption{Examples of the two failure modes motivating RG-LNS.}
\label{fig:motivation_examples}
\vspace{-6pt}
\end{figure}

We therefore establish a strong perception baseline by learning
directional compatibility with a ViT-Tiny (ViT-T) model using
hard-negative metric learning.
We pair its fixed compatibility scores with
Gallagher~\cite{gallagher2012jigsaw},
Pomeranz~\cite{pomeranz2011fully}, and linear programming
(LP)~\cite{yu2016solving}, forming three two-stage baselines under
identical visual evidence.
Yet their failed layouts on ImageNet-LSEJ under 2-pixel erosion
reveal two dominant residual failure modes in layout optimization,
as shown in Fig.~\ref{fig:motivation_examples}.
\textit{(a) Region shift}: a correctly assembled region is displaced
as a whole.
\textit{(b) Local ambiguity}: visually similar neighbors receive
comparable compatibility scores, making their relative positions
ambiguous.
Together, these modes account for 76.7--87.0\% of failed layouts
across the three baselines (Table~\ref{tab:motivation_analysis}).

\begin{table}[t]
\centering
\vspace{-3pt}
% \caption{Failure-mode distribution among failed layouts.}
\caption{Failure-mode distribution among failed ImageNet-LSEJ layouts under 2-pixel erosion.}
\label{tab:motivation_analysis}
\setlength{\tabcolsep}{0pt}
\setlength{\aboverulesep}{0.25ex}
\setlength{\belowrulesep}{0.25ex}
\setlength{\cmidrulesep}{0.20ex}
\renewcommand{\arraystretch}{0.90}
\begin{tabular*}{\columnwidth}{@{\extracolsep{\fill}}lccc@{}}
\toprule
Failure type
& Gallagher
& Pomeranz
& LP\\
\midrule
Region shift
& 202 (16.6\%) & 107 (10.3\%) & 135 (12.3\%)\\
Local ambiguity
& 731 (60.1\%) & 742 (71.6\%) & 823 (74.7\%)\\
Other failures
& 283 (23.3\%) & 188 (18.1\%) & 144 (13.1\%)\\
\midrule
Total
& 1,216 (100\%) & 1,037 (100\%) & 1,102 (100\%)\\
\bottomrule
\end{tabular*}
\vspace{-3pt}
\end{table}

\begin{figure*}[t]
\centering
% \vspace{-5pt}
\includegraphics[width=\textwidth]{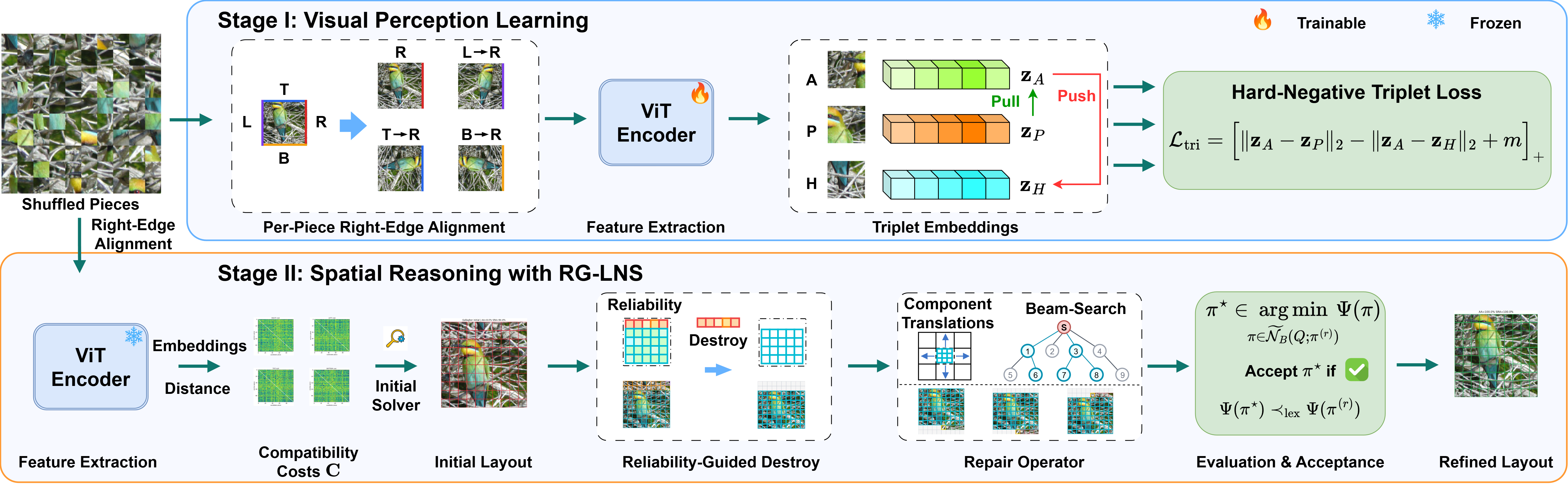}
\vspace{-15pt}
\caption{Overall framework with decoupled visual perception and spatial reasoning.
Stage I learns directional compatibility; Stage II uses a layout optimizer
for initialization and RG-LNS as a separate layout-correction stage, with the
visual model frozen.}
\label{fig:framework}
\vspace{-2pt}
\end{figure*}

% 引用了文献的版本，好像又不是很有必要，之前引言是担心没有充分说明我们的方法和以前论文的区别。
% Prior work uses paths and cycles in compatibility graphs to adjust
% compatibility scores and guide greedy reassembly~\cite{logeswaran2014solving}.
% To isolate spatial reasoning from visual perception, we instead keep
% the learned compatibility fixed and formulate layout correction as a
% separate combinatorial optimization problem.
% Both failure modes require coordinated changes to multiple positions
% while preserving reliable local relationships, making purely local
% adjustments insufficient.
% Large neighborhood search (LNS) is well suited to this setting
% ~\cite{shaw1998using,ropke2006adaptive,
% hottung2020neural,huang2023searching}.
% Because its effectiveness depends critically on neighborhood
% design~\cite{ye2025large}, the key question is which relationships to
% preserve and which positions to reconsider.

% 不额外引用文献的版本
To isolate spatial reasoning from visual perception, we keep the
learned compatibility fixed and formulate correction of the initial
layout as a separate combinatorial optimization problem.
Both failure modes require coordinated changes to multiple positions
while preserving reliable local relationships, making purely local
adjustments insufficient.
Large neighborhood search (LNS) is well suited to this
setting~\cite{shaw1998using,ropke2006adaptive,
hottung2020neural,huang2023searching}.
Because its effectiveness depends critically on neighborhood
design~\cite{ye2025large}, the key question is which relationships to
preserve and which positions to reconsider.

Accordingly, we propose \textbf{Reliability-Guided Large Neighborhood
Search (RG-LNS)}.
\textit{1) Reliability-Guided Destroy.}
We design the destroy operator to form reliable regions from mutually
strong piece matches supported by surrounding pieces.
It preserves the largest reliable region's internal arrangement while
releasing its absolute location and the remaining piece positions,
defining a structured search neighborhood.
\textit{2) Repair Operator.}
We introduce a repair operator that explores all feasible
translations of the preserved region.
The resulting constrained search space enables beam search to retain
and compare multiple layout hypotheses using richer evidence from
newly formed adjacencies.

% Our contributions are threefold.
% 1) We decouple visual perception from spatial reasoning to analyze
% failed layouts and identify region shift and local ambiguity as two
% dominant failure modes.
% 2) Motivated by these findings, we propose RG-LNS with a
% reliability-guided destroy operator and a repair operator to directly
% address the two failure modes.
% 3) We construct ImageNet-LSEJ for larger-grid evaluation.
% Across the three baselines, RG-LNS repairs 19.3--42.1\% of
% failures due to region shift and 13.9--26.8\% of those due to
% local ambiguity.
% It achieves state-of-the-art PA on GAP-5, JPwLEG-5, and
% ImageNet-LSEJ, exceeding the best competing methods by
% 33.4, 28.2, and 37.7 percentage points, respectively.

Our contributions are threefold.
1) We establish a strong ViT-T-based perception baseline and, under
identical visual evidence, identify region shift and local ambiguity
as two dominant residual failure modes in layout optimization.
2) We propose RG-LNS with a reliability-guided destroy operator and
a repair operator to directly address these two failure modes.
3) We construct ImageNet-LSEJ for larger-grid evaluation.
Across the three baselines, RG-LNS repairs 19.3--42.1\% of failures
due to region shift and 13.9--26.8\% of those due to local ambiguity.
It achieves state-of-the-art PA on GAP-5, JPwLEG-5, and
ImageNet-LSEJ, surpassing prior best results by
33.4, 28.2, and 37.7 percentage points, respectively.

% \vspace{-2pt}
\section{Proposed RG-LNS}
\label{sec:method}
% \vspace{-3pt}

\subsection{Framework Overview}
\label{sec:framework}
% \vspace{-2pt}

% Given a puzzle comprising $N=g^2$ unordered pieces with known orientations, let
% $\mathcal P=\{p_i\}_{i=1}^{N}$ denote the piece set and $\mathcal V_g$ the set of positions on a
% $g\!\times\!g$ grid. A complete layout $\pi:\mathcal P\rightarrow\mathcal V_g$ is a bijection between pieces
% and grid positions. Finding the optimal complete layout is an NP-hard combinatorial optimization problem over
% $N!$ candidate permutations~\cite{yu2016solving}. As shown in Fig.~\ref{fig:framework}, our framework comprises
% two stages: visual perception learning (Stage I) and spatial reasoning with RG-LNS (Stage II).

Given $N=g^2$ unordered pieces with known orientations, let
$\mathcal P=\{p_i\}_{i=1}^{N}$ be the piece set and $\mathcal V_g$ the
$g\!\times\!g$ grid positions.
A layout $\pi:\mathcal P\rightarrow\mathcal V_g$ is a bijection, whose
optimization over $N!$ permutations is NP-hard~\cite{yu2016solving}.
As shown in Fig.~\ref{fig:framework}, our framework comprises
two stages: visual perception learning (Stage I) and spatial reasoning with RG-LNS (Stage II).

Stage I learns directional compatibility. Let
$\mathcal D=\{\mathrm{T},\mathrm{R},\mathrm{B},\mathrm{L}\}$ denote the set of top, right,
bottom, and left directions, and let $\bar d$ be the direction opposite to $d\in\mathcal D$. For a piece $p_i$,
the transformation $T_d$ maps its edge in direction $d$ to a common canonical right-edge orientation
~\cite{rika2022edge2vec}. Let $f_\theta$ be a ViT-T embedding network shared across all pieces and directions
~\cite{dosovitskiy2021image}. The embedding of $p_i$ in direction $d$ is
$\mathbf z_i^d=f_\theta\!\left(T_d(p_i)\right)\in\mathbb R^q$, where $q$ is the embedding dimension.

During training, triplets $(A,P,H)$ are constructed from canonicalized
edge views. Here, $A$ is the anchor, $P$ is its true neighbor, and $H$
is a selected hard negative. Denoting their embeddings by
$\mathbf z_A$, $\mathbf z_P$, and $\mathbf z_H$, respectively, the
embedding network is optimized with the hard-negative triplet loss
\vspace{-2pt}
\begin{equation}
\vspace{-2pt}
\mathcal L_{\mathrm{tri}}
=
\left[
\left\|\mathbf z_A-\mathbf z_P\right\|_2
-
\left\|\mathbf z_A-\mathbf z_H\right\|_2
+m
\right]_+ ,
\label{eq:triplet_loss}
\end{equation}
where $m$ is the margin hyperparameter. After training, $f_\theta$ is
frozen. The $4N$ directional embeddings of an $N$-piece puzzle form
$\mathbf Z\in\mathbb R^{N\times4\times q}$. If $p_j$ is a candidate
neighbor of $p_i$ in direction $d$, their directional compatibility is
measured by the contacting-edge distance
$D_{ij}^{d}=\|\mathbf z_i^d-\mathbf z_j^{\bar d}\|_2$.
All pairwise directional distances form
$\mathbf D\in\mathbb R^{N\times N\times4}$.
Fixed optimizer-specific score preprocessing then yields
$\mathbf C\in\mathbb R^{N\times N\times4}$, where a smaller
$C_{ij}^{d}$ indicates higher directional compatibility.

% In Stage II, an existing solver first produces an initial result from compatibility costs $\mathbf C$. If the result
% is incomplete, it is greedily completed using the same directional compatibility, yielding the complete layout
% $\pi^{(0)}$. RG-LNS then refines this layout under the destroy--repair paradigm. The reliability-guided destroy
% operator preserves the internal relative positions of a reliable component while releasing its absolute position
% and the position assignments of the remaining pieces. The repair operator enumerates feasible component
% translations and completes the remaining pieces through beam search, producing multiple complete candidate layouts.
% All candidates are evaluated by the fixed objective $\Psi$ and accepted only if they strictly improve the current
% layout. Thus, RG-LNS can directly refine layouts from different solvers without modifying either the compatibility
% model or the initial solver.

In Stage II, a layout optimizer first constructs an initial layout from
the compatibility costs $\mathbf C$; if incomplete, it is completed
using the same fixed compatibility costs to obtain $\pi^{(0)}$.
With $\mathbf C$ fixed, RG-LNS treats $\pi^{(0)}$ as the initial
solution and formulates layout correction as a separate optimization
problem through reliability-guided destroy and repair under a strict
acceptance rule.

% \vspace{-5pt}
\subsection{Reliability-Guided Destroy}
\label{sec:destroy}
% \vspace{-2pt}

For direction $d$, let $r_{ij}^{d}$ denote the rank of candidate piece
$p_j$ in ascending order of compatibility cost $C_{ij}^{d}$. An adjacency
$(i,j,d)$ in the current layout $\pi^{(r)}$ means that $p_j$ lies in
direction $d$ from $p_i$, and is called a \emph{mutual Top-$K$ adjacency}
if $r_{ij}^{d}\le K$ and $r_{ji}^{\bar d}\le K$. When $K=1$, this
reduces to the classical Best Buddies criterion
~\cite{pomeranz2011fully}.

% A single mutual Top-$K$ adjacency can still be erroneous, so we further use local cycles to identify reliable
% adjacencies. If four pieces in the current layout occupy a $2\!\times\!2$ region and all four internal adjacencies
% among them are mutual Top-$K$ adjacencies, they form a complete mutual $2\!\times\!2$ cycle. We retain only mutual
% Top-$K$ adjacencies that participate in at least one such cycle and treat them as undirected edges in a reliability
% graph. The connected components of this graph form candidate reliable components. Among candidates of size at least
% $M$, we select the largest component and denote it by $Q$, where $M$ is the minimum component size.

% The reliability-guided destroy operator preserves the internal relative positions of $Q$ in the current layout,
% but releases its absolute position and removes the position assignments of the other $N-|Q|$ pieces. Consequently,
% the reliable component remains intact, while its global position and the arrangement of all remaining pieces can
% be reconsidered by the subsequent repair operator.

Since a single mutual Top-$K$ adjacency may be erroneous, we retain only
those supported by complete mutual $2\!\times\!2$ cycles. Four pieces
occupying a $2\!\times\!2$ region form such a cycle if all four internal
adjacencies are mutual Top-$K$. 
The retained adjacencies are treated as
undirected edges of a reliability graph. Its connected components define
candidate reliable regions, hereafter referred to as reliable components.
To preserve as much reliable structure as possible, we select the
largest component of size at least $M$ and denote it by $Q$.

% To formalize the search space induced by the destroy operator, let $\Pi_g$ be the set of all complete layouts on a
% $g\!\times\!g$ grid, let $\mathbf c_\pi(i)$ denote the coordinate of piece $p_i$ in layout $\pi$, and define
% $\boldsymbol\Delta_\pi(i,j)=\mathbf c_\pi(i)-\mathbf c_\pi(j)$. For all $i,j\in Q$, their relative positions in
% a candidate layout $\pi$ are required to match those in the current layout $\pi^{(r)}$. This defines the structured
% large neighborhood
% \begin{equation}
% \mathcal N(Q;\pi^{(r)})=
% \{\pi\in\Pi_g:
% \boldsymbol\Delta_\pi(i,j)=
% \boldsymbol\Delta_{\pi^{(r)}}(i,j)\}.
% \label{eq:structured_neighborhood}
% \end{equation}
% This neighborhood allows $Q$ to move as a whole and the remaining pieces to be rearranged, thereby releasing a set
% of coupled positional decisions rather than restricting the search to local piecewise swaps. If no reliable
% component of size at least $M$ exists, refinement is skipped and the current layout is retained.

The destroy operator preserves the relative positions within $Q$ while
releasing its absolute position and the assignments of the other
$N-|Q|$ pieces. To formalize the resulting search space, let $\Pi_g$ be
the set of complete layouts on a $g\!\times\!g$ grid,
$\mathbf c_\pi(i)$ the coordinate of $p_i$ in layout $\pi$, and
$\boldsymbol\Delta_\pi(i,j)=\mathbf c_\pi(i)-\mathbf c_\pi(j)$.
Requiring
$\boldsymbol\Delta_\pi(i,j)=
\boldsymbol\Delta_{\pi^{(r)}}(i,j)$
for all $i,j\in Q$ defines the structured large neighborhood
\vspace{-2pt}
\begin{equation}
\vspace{-2pt}
\mathcal N(Q;\pi^{(r)})=
\{\pi\in\Pi_g:
\boldsymbol\Delta_\pi(i,j)=
\boldsymbol\Delta_{\pi^{(r)}}(i,j)\}.
\label{eq:structured_neighborhood}
\end{equation}
This neighborhood allows $Q$ to move as a whole and the remaining pieces to be rearranged, thereby releasing a set of coupled positional decisions rather than restricting the search to local piecewise swaps. If no reliable component of size at least $M$ exists, RG-LNS is skipped and the current layout is retained.

\begin{table*}[t]
\centering
% \vspace{-5pt}
\caption{Results on the public GAP and JPwLEG-5 benchmarks.
Prior-method results are from PuzzleFlow (CVPR 2026)~\cite{shahar2026missing},
except the JPwLEG-5 results of methods
marked by $^\dagger$, which are from PuzLM (ECCV 2026)~\cite{elkin2026puzlm}.
``ViT-T +'' denotes a baseline combining our directional
compatibility with the listed layout optimizer; ``+ RG-LNS'' adds our
layout-correction stage. Bold and gray shading mark within-group improvements
and column-best results, respectively; this notation also applies
to Table~\ref{tab:lsej_erosion_comparison}.}
\label{tab:gap_comparison}
\label{tab:jpwleg_comparison}
\setlength{\tabcolsep}{3pt}
\setlength{\aboverulesep}{0.25ex}
\setlength{\belowrulesep}{0.25ex}
\setlength{\cmidrulesep}{0.20ex}
\renewcommand{\arraystretch}{0.90}
\begin{tabular*}{\textwidth}{
@{\extracolsep{\fill}}l*{9}{c}@{}}
\toprule
\multirow{2}{*}{Method}
& \multicolumn{3}{c}{GAP-3 ($3\!\times\!3$)}
& \multicolumn{3}{c}{GAP-5 ($5\!\times\!5$)}
& \multicolumn{3}{c}{JPwLEG-5 ($5\!\times\!5$)}\\
\cmidrule(lr){2-4}
\cmidrule(lr){5-7}
\cmidrule(lr){8-10}
& PA (\%)$\uparrow$ & AA (\%)$\uparrow$ & SRA (\%)$\uparrow$
& PA (\%)$\uparrow$ & AA (\%)$\uparrow$ & SRA (\%)$\uparrow$
& PA (\%)$\uparrow$ & AA (\%)$\uparrow$ & SRA (\%)$\uparrow$\\
\midrule
Pomeranz\venuecite{CVPR 2011}{pomeranz2011fully}
& 0.0 & 11.6 & 8.6
& 0.0 & 4.1 & 3.7
& -- & -- & --\\

GA\venuecite{CVPR 2013}{sholomon2013genetic}
& 0.0 & 11.1 & 8.5
& 0.0 & 11.1 & 8.5
& -- & -- & --\\

JigsawGAN\venuecite{TIP 2022}{li2021jigsawgan}
& 4.6 & 45.3 & 35.9
& 0.0 & 18.0 & 12.0
& -- & -- & --\\

DiffAssemble$^\dagger$\venuecite{CVPR 2024}{scarpellini2024diffassemble}
& 16.4 & 50.5 & 43.4
& 0.0 & 21.9 & 14.7
& 16.4 & 63.0 & --\\

JPDVT$^\dagger$\venuecite{CVPR 2024}{liu2024solving}
& 0.0 & 11.2 & 8.4
& 0.0 & 3.9 & 3.2
& 0.0 & 4.1 & --\\

ERL-MPP\venuecite{AAAI 2025}{song2025erl}
& -- & -- & --
& -- & -- & --
& 18.6 & 52.7 & --\\

FCViT$^\dagger$\venuecite{ESWA 2025}{kim2025solving}
& 25.2 & 60.7 & 47.6
& 0.0 & 20.4 & 13.8
& 2.5 & 43.2 & --\\

PuzLM\venuecite{ECCV 2026}{elkin2026puzlm}
& 0.0 & 14.8 & 9.9
& 0.0 & 7.8 & 4.5
& 32.5 & \bestcell{72.1} & --\\

PuzzleFlow\venuecite{CVPR 2026}{shahar2026missing}
& 28.5 & \bestcell{62.9} & 55.7
& 0.3 & 29.1 & 19.8
& 0.0 & 29.0 & --\\
\midrule
ViT-T + Gallagher
& 24.4 & 33.7 & 63.2
& 15.2 & 30.7 & 62.4
& 39.6 & 49.4 & 83.4\\

\quad \textbf{+ RG-LNS (Ours)}
& \improved{31.5} & \improved{38.9} & \improved{68.1}
& \improved{30.9} & \improved{45.6} & \improved{74.4}
& \improved{50.8} & \improved{58.3} & \improved{89.3}\\
\midrule
ViT-T + Pomeranz
& 30.2 & 38.2 & 68.0
& 24.7 & 40.6 & 70.9
& 49.1 & 57.4 & 88.1\\

\quad \textbf{+ RG-LNS (Ours)}
& \improved{33.7} & \improved{41.1} & \improved{70.0}
& \improved{32.9} & \improved{48.7} & \bestcell{75.8}
& \improved{54.4} & \improved{62.2} & \improved{90.1}\\
\midrule
ViT-T + LP
& 28.6 & 38.6 & 65.6
& 21.1 & 38.0 & 65.2
& 52.2 & 63.6 & 86.4\\

\quad \textbf{+ RG-LNS (Ours)}
& \bestcell{35.5} & \improved{43.6} & \bestcell{70.3}
& \bestcell{33.7} & \bestcell{49.5} & \improved{74.4}
& \bestcell{60.7} & \improved{69.1} & \bestcell{90.9}\\
\bottomrule
\end{tabular*}
\end{table*}

\begin{table}[t]
\centering
\vspace{-2pt}
\caption{Results reproduced by us on ImageNet-LSEJ ($10\!\times\!10$).}
\label{tab:lsej_erosion_comparison}
\setlength{\tabcolsep}{2.5pt}
\setlength{\aboverulesep}{0.25ex}
\setlength{\belowrulesep}{0.25ex}
\setlength{\cmidrulesep}{0.20ex}
\renewcommand{\arraystretch}{0.90}
\begin{tabular}{@{}lcccccc@{}}
\toprule
\multirow{2}{*}{Method}
& \multicolumn{3}{c}{2-pixel erosion}
& \multicolumn{3}{c}{5-pixel erosion}\\
\cmidrule(lr){2-4}\cmidrule(lr){5-7}
& PA & AA & SRA
& PA & AA & SRA\\
\midrule
Gallagher\venuecite{CVPR 2012}{gallagher2012jigsaw}
& 8.3 & 39.9 & 62.8 & 0.0 & 3.1 & 23.7\\
JigsawGAN\venuecite{TIP 2022}{li2021jigsawgan}
& 0.0 & 2.1 & 2.2 & 0.0 & 2.1 & 2.0\\
Edge2Vec\venuecite{arXiv 2022}{rika2022edge2vec}
& 18.2 & 55.7 & 75.3 & 0.2 & 10.8 & 39.8\\
JPDVT\venuecite{CVPR 2024}{liu2024solving}
& 0.0 & 1.5 & 3.4 & 0.0 & 1.2 & 1.5\\
DiffAssemble\venuecite{CVPR 2024}{scarpellini2024diffassemble}
& 0.0 & 1.6 & 1.4 & 0.0 & 1.5 & 1.3\\
FCViT\venuecite{ESWA 2025}{kim2025solving}
& 0.0 & 1.0 & 7.2 & 0.0 & 1.0 & 12.5\\
PuzzleFlow\venuecite{CVPR 2026}{shahar2026missing}
& 0.0 & 7.3 & 4.4 & 0.0 & 6.1 & 3.7\\
\midrule
ViT-T + Gallagher
& 39.2 & 72.1 & 86.8 & 5.9 & 32.3 & 61.1\\
\quad \textbf{+ RG-LNS (Ours)}
& \improved{53.8} & \improved{83.9} & \improved{91.6}
& \improved{19.7} & \improved{53.1} & \improved{74.9}\\
\midrule
ViT-T + Pomeranz
& 48.1 & 82.8 & 90.5 & 16.6 & 53.0 & 72.7\\
\quad \textbf{+ RG-LNS (Ours)}
& \improved{54.8} & \bestcell{86.7} & \bestcell{92.1}
& \bestcell{23.2} & \bestcell{59.8} & \bestcell{77.6}\\
\midrule
ViT-T + LP
& 44.9 & 80.9 & 88.5 & 9.2 & 39.2 & 63.1\\
\quad \textbf{+ RG-LNS (Ours)}
& \bestcell{55.9} & \improved{85.7} & \improved{91.2}
& \improved{18.6} & \improved{50.6} & \improved{72.0}\\
\bottomrule
\end{tabular}
% \vspace{-5pt}
\end{table}

\vspace{-2pt}
\subsection{Repair Operator}
\label{sec:repair}
\vspace{-1pt}

\noindent\textbf{Feasible Component Translations.}
To correct region shifts, the repair operator explores all feasible
translations of component $Q$.
Let $[r_{\min},r_{\max}]$ and $[c_{\min},c_{\max}]$ be its row
and column ranges in the current layout $\pi^{(r)}$. The integer
translations that keep $Q$ within the puzzle grid form
\vspace{-3pt}
\begin{equation}
\vspace{-4pt}
\begin{aligned}
\mathcal T(Q;\pi^{(r)})=\{&
(\Delta r,\Delta c)\in\mathbb Z^2:\\
&0\le r_{\min}+\Delta r,\quad
r_{\max}+\Delta r<g,\\
&0\le c_{\min}+\Delta c,\quad
c_{\max}+\Delta c<g\}.
\end{aligned}
\label{eq:translations}
\end{equation}
For each $t\in\mathcal T(Q;\pi^{(r)})$, translating $Q$ by $t$ yields
a partial layout $\sigma_t$ that contains only the placed component and
preserves its internal relative positions.

% 束搜索通过探索多种可能的空间安排，利用更完整的邻接信息消解低可靠区域中的拼装混淆。
\noindent\textbf{Beam-Search Completion.}
Given $\sigma_t$, the repair operator places the remaining
$n=N-|Q|$ pieces through beam search.
It retains alternative arrangements so that they can be
compared using additional adjacency information as the
layout is completed.
For a partial layout $\sigma$,
let $\mathcal E(\sigma)$ denote the occupied grid adjacencies. Each
$(a,b,d)\in\mathcal E(\sigma)$ means that $p_b$ lies in direction $d$
from $p_a$; horizontal and vertical adjacencies are counted once, from
left to right and top to bottom, respectively. Partial layouts are ranked
and pruned by their mean compatibility cost
\vspace{-3pt}
\begin{equation}
\vspace{-1pt}
F(\sigma)=
\frac{1}{|\mathcal E(\sigma)|}
\sum_{(a,b,d)\in\mathcal E(\sigma)}
C_{ab}^{d}.
\label{eq:partial_layout_score}
\end{equation}

Beam search places one piece at each depth. For every partial layout, it
selects the empty cells with the most placed neighbors and enumerates their
pairings with the remaining pieces. The resulting child states are pooled,
ranked by Eq.~\eqref{eq:partial_layout_score}, and deduplicated, after
which only the $B$ lowest-cost states are retained. This process continues
until complete layouts are obtained.

The algorithm also maintains a deterministic greedy completion path,
selecting at each step the pairing with the lowest mean cost over newly
introduced adjacencies. When $B=1$, only this greedy result is retained;
when $B>1$, up to $B-1$ distinct beam-search results are added. Thus, each
translation $t$ yields at most $B$ complete layouts, denoted by
$\mathcal C_B(t)$.

% The structured large neighborhood defined by the destroy operator contains
% $|\mathcal T(Q;\pi^{(r)})|\,n!$ complete layouts. The repair operator retains the candidate set
% \begin{equation}
% \widetilde{\mathcal N}_B(Q;\pi^{(r)})
% =
% \bigcup_{t\in\mathcal T(Q;\pi^{(r)})}
% \mathcal C_B(t)
% \subseteq
% \mathcal N(Q;\pi^{(r)}),
% \label{eq:explored_neighborhood}
% \end{equation}
% whose size is at most $B|\mathcal T(Q;\pi^{(r)})|$. Translation enumeration and beam search therefore provide
% an approximate search over the structured large neighborhood, allowing RG-LNS to adjust both the component
% position and the arrangement of the remaining pieces using a finite candidate set.

The structured large neighborhood contains
$|\mathcal T(Q;\pi^{(r)})|\,n!$ complete layouts, whereas the repair
operator explores
\vspace{-2pt}
\begin{equation}
\vspace{-4pt}
\widetilde{\mathcal N}_B(Q;\pi^{(r)})
=
\bigcup_{t\in\mathcal T(Q;\pi^{(r)})}
\mathcal C_B(t)
\subseteq
\mathcal N(Q;\pi^{(r)}),
\label{eq:explored_neighborhood}
\end{equation}
whose size is at most $B|\mathcal T(Q;\pi^{(r)})|$.
Thus, the repair operator approximates the factorial neighborhood
with a bounded set of completed candidates.

\vspace{-2pt}
\subsection{Layout Evaluation and Acceptance}
\label{sec:evaluation_acceptance}
\vspace{-1pt}

% A component translation is evaluated by its completed layout rather than
% its local boundary cost. For a complete layout $\pi$, let $F(\pi)$ be
% its mean compatibility cost defined in Eq.~\eqref{eq:partial_layout_score},
% and let $M_1(\pi)$ denote its number of mutual Top-1 adjacencies. 
% % We use the lexicographic objective
% % $\Psi(\pi)=\bigl(F(\pi),-M_1(\pi)\bigr)$, which first minimizes
% % $F(\pi)$ and, only in the event of a tie, maximizes $M_1(\pi)$.
% We use the lexicographic objective
% $\Psi(\pi)=\bigl(F(\pi),-M_1(\pi)\bigr)$ and compare objective values
% using the strict order $\prec_{\mathrm{lex}}$~\cite{shakerinava2025beyond}:
% it first minimizes $F(\pi)$ and, only in the event of a tie, maximizes
% $M_1(\pi)$.
% For each feasible translation $t$, its representative layout is
% $\widehat{\pi}(t)\in
% \arg\min_{\pi\in\mathcal C_B(t)}\Psi(\pi)$.

% Among all representative layouts and the current layout $\pi^{(r)}$,
% let $\pi^\star$ denote the candidate with the smallest $\Psi$. RG-LNS
% accepts it only if it strictly improves the current layout:

We evaluate each translation by its completed layout rather than its
local boundary cost.
For a complete layout $\pi$, let $F(\pi)$ be its mean compatibility
cost from Eq.~\eqref{eq:partial_layout_score} and $M_1(\pi)$ its number
of mutual Top-1 adjacencies.
We compare $\Psi(\pi)=\bigl(F(\pi),-M_1(\pi)\bigr)$ using the strict
lexicographic order $\prec_{\mathrm{lex}}$~\cite{shakerinava2025beyond},
first minimizing $F(\pi)$ and breaking ties by maximizing $M_1(\pi)$.
For each translation $t$, let
$\widehat{\pi}(t)\in\arg\min_{\pi\in\mathcal C_B(t)}\Psi(\pi)$.
Let $\pi^\star$ minimize $\Psi$ over these representatives and the
current layout $\pi^{(r)}$; RG-LNS accepts it only under strict
improvement:

\vspace{-3pt}
\begin{equation}
\vspace{-4pt}
\pi^{(r+1)}=
\begin{cases}
\pi^\star,
&
\Psi(\pi^\star)
\prec_{\mathrm{lex}}
\Psi(\pi^{(r)}),\\
\pi^{(r)},
&
\text{otherwise}.
\end{cases}
\label{eq:acceptance}
\end{equation}

% \vspace{-2pt}
\section{Experimental Results}
\label{sec:experiments}
% \vspace{-2pt}

\subsection{Experimental Settings}
% \vspace{-2pt}
We evaluate on two public benchmarks and our ImageNet-LSEJ dataset,
with splits reported in training, validation, and test order:
1) \textbf{GAP}~\cite{shahar2026missing}, comprising $3\!\times\!3$ and
$5\!\times\!5$ puzzles with irregular eroded fragments
(14k/3k/3k); 2) \textbf{JPwLEG-5}~\cite{song2023siamese}, comprising
$5\!\times\!5$ puzzles with large gaps (9k/1k/2k), evaluated under
the no-fixed-center protocol, excluding fixed-center methods; 
and 3) \textbf{ImageNet Large-Scale Eroded Jigsaw
(ImageNet-LSEJ)}, our $10\!\times\!10$ benchmark derived from
ImageNet~\cite{deng2009imagenet}, with $50\!\times\!50$-pixel pieces
under 2- and 5-pixel erosion (9k/1k/2k).

We report \textbf{perfect accuracy (PA)}, \textbf{absolute accuracy (AA)}, and \textbf{spatial relationship accuracy (SRA)}, measuring complete-layout
recovery, correct piece positions, and correct spatial relations
between adjacent pieces, respectively.
ImageNet-LSEJ results use 2-pixel erosion unless both widths are shown.
For GAP and JPwLEG, we use published results under matching protocols.
On ImageNet-LSEJ, all competing methods are reproduced using public
implementations when available and otherwise following their original
papers. Learning-based methods are trained on the same split.

For each setting, we train and freeze an ImageNet-pretrained ViT-Tiny
for 150 epochs using $224\!\times\!224$ inputs, 128-dimensional
embeddings, and a triplet margin of $m=0.2$. We construct three
two-stage baselines by pairing the fixed ViT-T compatibility scores with Gallagher~\cite{gallagher2012jigsaw},
Pomeranz~\cite{pomeranz2011fully}, and LP~\cite{yu2016solving}
as initial layout optimizers. This design evaluates layout correction
under identical visual evidence. Unless otherwise specified, RG-LNS uses $K=3$,
$M=4$, and $B=4$ in a single destroy--repair pass. 
% Ground-truth test permutations are used only for evaluation and failure statistics,
% never for training or correction.

% \vspace{-3pt}
\subsection{Comparison with Existing Methods}
% \vspace{-2pt}

% Across every evaluated setting and metric, RG-LNS consistently
% improves all three ViT-T-based baselines
% (Tables~\ref{tab:gap_comparison}
% and~\ref{tab:lsej_erosion_comparison}).
% On the public benchmarks, RG-LNS achieves the best results on
% five of the six GAP metrics. On GAP-5, PA, AA, and SRA exceed
% the previous best results by 33.4, 20.4, and 56.0 percentage
% points, respectively. On JPwLEG-5, PA reaches 60.7\%,
% surpassing the previous best by 28.2 percentage points.
% On ImageNet-LSEJ, the best PA, AA, and SRA under 2-pixel
% erosion reach 55.9\%, 86.7\%, and 92.1\%, respectively,
% outperforming the reproduced existing methods.
% The gains persist under 5-pixel erosion, indicating robustness to
% stronger boundary degradation.

Across every evaluated setting and metric, RG-LNS improves all three
ViT-T-based baselines (Tables~\ref{tab:gap_comparison}
and~\ref{tab:lsej_erosion_comparison}).
On the public benchmarks, it achieves the best results on five of the
six GAP metrics, improving the prior-best PA, AA, and SRA on GAP-5 by
33.4, 20.4, and 56.0 percentage points, respectively.
On JPwLEG-5, it improves the prior-best PA by 28.2 percentage points.
On ImageNet-LSEJ, the best 2-pixel PA, AA, and SRA reach
55.9\%, 86.7\%, and 92.1\%, with gains persisting under 5-pixel
erosion.

% \vspace{-3pt}
\subsection{Ablation Study}
\label{sec:ablation}
% \vspace{-2pt}

% Table~\ref{tab:ablation} confirms the effectiveness of our learned
% compatibility and each component of RG-LNS.
% Replacing Gallagher's Mahalanobis Gradient Compatibility (MGC) with
% our ViT-T compatibility substantially improves
% PA across all three datasets.
% Reliability-guided destroy provides further gains by preserving
% reliable local structure, while component translation and beam-search
% completion yield additional improvements by addressing region shifts
% and local ambiguities, respectively.
% Figure~\ref{fig:hyperparameter_sensitivity} shows how $K$, $M$, and
% $B$ affect accuracy and runtime. Balancing both, we set
% $(K,M,B)=(3,4,4)$.

\begin{figure}[!t]
\centering
\includegraphics[width=\columnwidth]{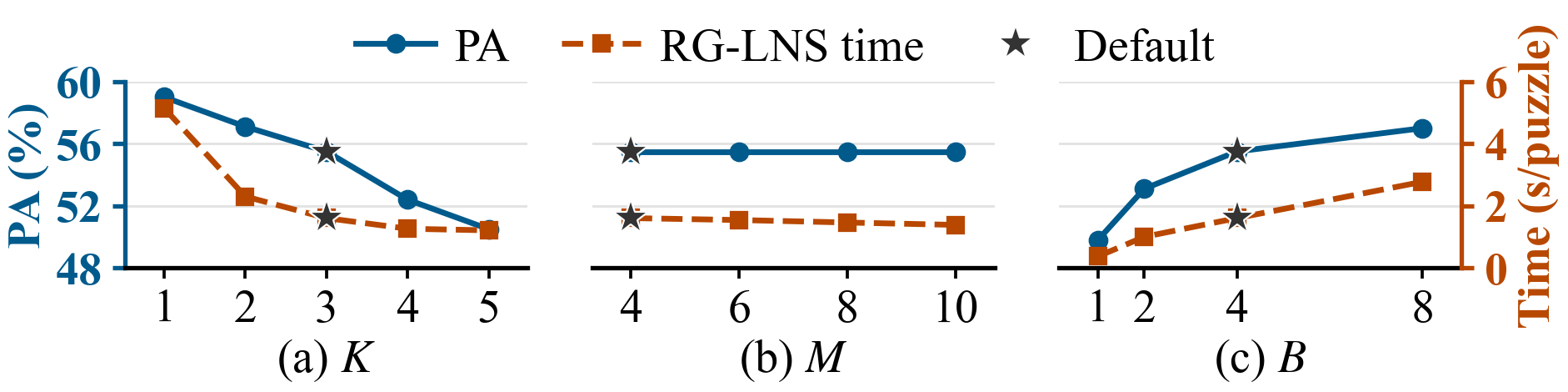}
\par
\vspace{-3pt}
\caption{Effects of $K$, $M$, and $B$ on PA and RG-LNS runtime
on the ImageNet-LSEJ validation set (2 px) with ViT-T + Gallagher.}
\label{fig:hyperparameter_sensitivity}
\vspace{-2pt}
\end{figure}

Table~\ref{tab:ablation} shows that our learned compatibility improves
PA across all three datasets.
Reliability-guided destroy, component translation, and beam-search
completion provide further gains by preserving reliable structure,
correcting region shifts, and resolving local ambiguities, respectively.
Figure~\ref{fig:hyperparameter_sensitivity} shows the accuracy--runtime
trade-off, motivating $(K,M,B)=(3,4,4)$.

\begin{table}[H]
\centering
\vspace{-14pt}
\caption{Cumulative ablation on the ViT-T + Gallagher baseline (PA, \%);
RG-LNS rows use $B=1$ except the last ($B=4$).}
\label{tab:ablation}
\setlength{\tabcolsep}{2.5pt}
\setlength{\aboverulesep}{0.25ex}
\setlength{\belowrulesep}{0.25ex}
\setlength{\cmidrulesep}{0.20ex}
\renewcommand{\arraystretch}{0.90}
\begin{tabular*}{\columnwidth}{@{\extracolsep{\fill}}lccc@{}}
\toprule
Method & ImageNet-LSEJ & GAP-5 & JPwLEG-5\\
\midrule
MGC + Gallagher~\cite{gallagher2012jigsaw}
& 8.3 & 0.0 & 10.1\\
ViT-T + Gallagher
& 39.2 & 15.2 & 39.6\\
+ Reliability-Guided Destroy
& 46.7 & 19.0 & 43.5\\
+ Component Translations
& 48.9 & 23.5 & 47.9\\
+ Beam-Search Completion
& \textbf{53.8} & \textbf{30.9} & \textbf{50.8}\\
\bottomrule
\end{tabular*}
\vspace{-12pt}
\end{table}

% Figure~\ref{fig:hyperparameter_sensitivity} shows that $K$, $M$, and
% $B$ jointly control the trade-off between accuracy and runtime.
% Considering both factors, we set $(K,M,B)=(3,4,4)$, which maintains
% strong PA while keeping the layout-correction time moderate.

\vspace{-4pt}
\subsection{Layout Correction Analysis}
\label{sec:correction_analysis}
% \vspace{-2pt}

Table~\ref{tab:repair_damage} examines whether RG-LNS corrects
failed layouts without substantially sacrificing initially correct
ones.
A repair (R) denotes an initially failed layout becoming fully
correct, whereas a damage (D) denotes an initially correct layout
becoming incorrect.
Across the 15 baseline--setting combinations, RG-LNS repairs
111--477 failed layouts while damaging only 0--25 correct ones,
showing a clear net improvement in complete-layout recovery.

To identify the source of these gains, Table~\ref{tab:failure_repair}
tracks the same 2-pixel ImageNet-LSEJ failures analyzed in
Table~\ref{tab:motivation_analysis} before and after RG-LNS.
RG-LNS repairs 19.3--42.1\% of failures attributed to region shift
and 13.9--26.8\% of those attributed to local ambiguity,
compared with only 2.1--6.4\% of other failures.
These results confirm that the gains of RG-LNS arise primarily from
correcting the two failure modes that motivate its design.

% Table~\ref{tab:repair_damage} reports repairs (failed to correct) and
% damages (correct to incorrect).
% Across the 15 baseline--setting combinations, RG-LNS repairs
% 111--477 layouts while damaging only 0--25.
% Table~\ref{tab:failure_repair} further shows that it removes
% 19.3--42.1\% of region-shift and 13.9--26.8\% of local-ambiguity
% failures, compared with 2.1--6.4\% of other failures.
% Thus, its gains arise primarily from the two targeted failure modes.

\begin{table}[H]
\centering
\vspace{-15pt}
\caption{Complete-layout repair/damage counts, shown as R$\,|\,$D.}
\label{tab:repair_damage}
\setlength{\tabcolsep}{1.0pt}
\setlength{\aboverulesep}{0.25ex}
\setlength{\belowrulesep}{0.25ex}
\setlength{\cmidrulesep}{0.20ex}
\renewcommand{\arraystretch}{0.90}
\begin{tabular*}{\columnwidth}{@{\extracolsep{\fill}}lccccc@{}}
\toprule
\multirow{2}{*}{Baseline}
& \multicolumn{2}{c}{ImageNet-LSEJ}
& \multicolumn{2}{c}{GAP}
& JPwLEG\\
\cmidrule(lr){2-3}
\cmidrule(lr){4-5}
\cmidrule(lr){6-6}
& 2px & 5px
& $3\!\times\!3$ & $5\!\times\!5$
& $5\!\times\!5$\\
\midrule
Gallagher
& $299\,|\,8$ & $274\,|\,0$
& $239\,|\,24$ & $477\,|\,8$
& $230\,|\,7$\\
Pomeranz
& $138\,|\,6$ & $138\,|\,4$
& $130\,|\,25$ & $260\,|\,15$
& $111\,|\,5$\\
LP
& $224\,|\,4$ & $191\,|\,1$
& $230\,|\,23$ & $396\,|\,18$
& $173\,|\,3$\\
\bottomrule
\end{tabular*}
\vspace{-10pt}
\end{table}

\begin{table}[H]
\centering
\vspace{-13pt}
\caption{Failure counts before and after RG-LNS.}
\label{tab:failure_repair}
\setlength{\tabcolsep}{1.5pt}
\setlength{\aboverulesep}{0.25ex}
\setlength{\belowrulesep}{0.25ex}
\setlength{\cmidrulesep}{0.20ex}
\renewcommand{\arraystretch}{0.90}
\begin{tabular*}{\columnwidth}{@{\extracolsep{\fill}}lccc@{}}
\toprule
\multirow{2}{*}{Failure type}
& \multicolumn{3}{c}{Initial $\rightarrow$ Remaining}\\
\cmidrule(lr){2-4}
& Gallagher & Pomeranz & LP\\
\midrule
Region shift
& 202$\rightarrow$117
& 107$\rightarrow$76
& 135$\rightarrow$109\\
Local ambiguity
& 731$\rightarrow$535
& 742$\rightarrow$639
& 823$\rightarrow$631\\
Other failures
& 283$\rightarrow$265
& 188$\rightarrow$184
& 144$\rightarrow$138\\
\midrule
Total
& 1,216$\rightarrow$917
& 1,037$\rightarrow$899
& 1,102$\rightarrow$878\\
\bottomrule
\end{tabular*}
\vspace{-15pt}
\end{table}

\vspace{-2pt}
\subsection{Runtime Analysis}
\label{sec:efficiency}
\vspace{-1pt}

Runtime is measured on an NVIDIA RTX 4090 GPU and an Intel Xeon
Silver 4314 CPU over 180 puzzles after 20 warm-up runs, excluding I/O.
Table~\ref{tab:runtime} reports full-pipeline runtimes below
0.25\,s for $5\!\times\!5$ puzzles and 1.9\,s for
$10\!\times\!10$ puzzles, showing that RG-LNS remains practical
despite exploring multiple candidates.

\begin{table}[H]
\centering
\vspace{-13pt}
\caption{Mean runtime (s/puzzle): baseline $\rightarrow$ baseline + RG-LNS.}
\label{tab:runtime}
\setlength{\tabcolsep}{2.5pt}
\setlength{\aboverulesep}{0.25ex}
\setlength{\belowrulesep}{0.25ex}
\renewcommand{\arraystretch}{0.90}
\begin{tabular*}{\columnwidth}{@{\extracolsep{\fill}}lccc@{}}
\toprule
Dataset & Gallagher & Pomeranz & LP\\
\midrule
ImageNet-LSEJ & 0.392$\rightarrow$1.171 & 1.163$\rightarrow$1.735 & 0.364$\rightarrow$1.888\\
GAP-5 & 0.099$\rightarrow$0.235 & 0.171$\rightarrow$0.243 & 0.103$\rightarrow$0.235\\
JPwLEG-5 & 0.092$\rightarrow$0.140 & 0.165$\rightarrow$0.193 & 0.108$\rightarrow$0.178\\
\bottomrule
\end{tabular*}
\vspace{-8pt}
\end{table}

\FloatBarrier

% \vspace{-2pt}
\section{Conclusion}
\label{sec:conclusion}
\vspace{-2pt}

% We presented RG-LNS, which formulates the correction of assembled
% eroded-jigsaw layouts as a separate optimization problem under fixed directional compatibility. Motivated by region shift and local ambiguity,
% RG-LNS relocates a reliable region as a unit and retains multiple
% plausible arrangements to exploit newly formed neighboring relationships.
% We also introduced ImageNet-LSEJ for larger-grid evaluation.
% Experiments on three datasets with three two-stage baselines demonstrate
% consistent gains and state-of-the-art PA.
% Future work will extend RG-LNS to puzzles with unknown piece orientations.

% We presented RG-LNS, which formulates eroded-jigsaw layout correction
% as a separate optimization problem under fixed directional compatibility.
% To address region shift and local ambiguity, RG-LNS relocates a reliable
% region as a unit and retains multiple plausible arrangements to exploit
% newly formed adjacencies.
% We also established a strong ViT-T-based perception baseline,
% introduced ImageNet-LSEJ for larger-grid evaluation, and made all
% code and data publicly available.
% Experiments across three datasets and three two-stage baselines demonstrate
% consistent gains and state-of-the-art PA.
% Future work will extend RG-LNS to puzzles with unknown piece orientations.

We presented RG-LNS for eroded-jigsaw layout correction under fixed
directional compatibility.
It addresses region shift and local ambiguity by relocating reliable
regions and retaining multiple repairs evaluated through newly formed
adjacencies.
We also established a strong ViT-T-based perception baseline,
introduced ImageNet-LSEJ, and made all code and data publicly available.
Across three datasets and three two-stage baselines, RG-LNS achieves
consistent gains and state-of-the-art PA.
Future work will extend RG-LNS to puzzles with unknown piece orientations.

\clearpage
\bibliographystyle{IEEEbib_abbrv}  % 只改了名字缩写
\bibliography{strings,refs}

\end{document}